\documentclass{article} 
\usepackage{iclr2024_conference,times}

\usepackage{microtype}
\usepackage{graphicx}
\usepackage{epsfig}
\usepackage{booktabs}
\usepackage{amsmath}
\usepackage{amssymb}
\usepackage{mathtools}
\usepackage{amsthm}
\usepackage{multirow}
\usepackage{subfloat}
\usepackage{subfig}
\usepackage{tabulary}
\usepackage[dvipsnames]{xcolor}
\usepackage{soul}
\usepackage{xspace}
\usepackage{adjustbox}
\usepackage{array}
\usepackage{transparent}
\usepackage{algorithm}
\usepackage{listings}
\usepackage{url}

\usepackage{hyperref}
\hypersetup{urlcolor=teal}
\hypersetup{linkbordercolor=teal,citebordercolor=teal,urlbordercolor=teal}

\usepackage[capitalize,noabbrev]{cleveref}

\newcommand{\bd}[1]{\textbf{#1}}
\newcommand{\app}{\raise.17ex\hbox{$\scriptstyle\sim$}}

\def\x{$\times$}
\newcolumntype{x}[1]{>{\centering\arraybackslash}p{#1pt}}

\newlength\savewidth\newcommand\shline{\noalign{\global\savewidth\arrayrulewidth
  \global\arrayrulewidth 1pt}\hline\noalign{\global\arrayrulewidth\savewidth}}

\theoremstyle{plain}

\theoremstyle{definition}

\theoremstyle{remark}

\usepackage[textsize=tiny]{todonotes}

\title{ds-tfcnet: style-invariant temporal reasoning under domain shift}

\author{José  E. Lorenzo, Juan  F. Quintero, Pedro R. Félix, Enrique D. Gallardo\\
\\Universidad de Guadalajara\\
\texttt{jose.enrico.lorenzo@outlook.com} \\
}

\iclrfinalcopy 

\begin{document}

\maketitle

\begin{abstract}
Video temporal reasoning models are commonly evaluated on static-unbiased benchmarks such as CATER and Diving48, where background and object cues are controlled within each dataset. However, controlling static bias inside a single visual domain does not guarantee robustness to \emph{appearance and style distribution shifts} at test time. In this paper, we investigate the generalization and robustness of Temporal Fully Connected Networks (TFCNets) under visual domain shifts. First, we introduce a content-preserving robustness benchmark suite, \textbf{CATER-Style} and \textbf{Diving48-Style}, constructed by transforming the testing splits of CATER and Diving48 into diverse visual domains using {TeleStyle V2}. Leveraging TeleStyle V2's support for all four content-style regimes—Realistic-and-Realistic (RnR), Realistic-and-Stylized (RnS), Stylized-and-Realistic (SnR), and Stylized-and-Stylized (SnS)—we stress-test both real-world action reasoning (Diving48) and synthetic object permanence (CATER, including sim-to-real SnR shifts) while keeping ground-truth temporal dynamics intact. Second, we propose \textbf{DS-TFCNet} (Domain-Shift TFCNet), which preserves TFCNet's efficient global temporal receptive field while decoupling temporal reasoning from domain-specific appearance statistics via a Style-Normalized TFC (SN-TFC) operation, clip-consistent feature-style perturbation (MixStyle), and dual-level spatial and temporal-relation domain alignment.
\end{abstract}

\section{Introduction}
Temporal reasoning in videos requires computer vision models to understand complicated spatiotemporal patterns and reason among frames, which is often studied in the form of video classification. Many spatiotemporal learning models, especially 3D CNNs \cite{DBLP:conf/cvpr/CarreiraZ17,nonlocal,DBLP:journals/corr/abs-1812-03982,zhangv4d,zhang2022tfcnet}, have achieved strong accuracy on mainstream benchmarks such as Kinetics-400 \cite{DBLP:conf/cvpr/CarreiraZ17}. However, prior works \cite{Girdhar2020CATER:,Li_2018_ECCV} demonstrate that mainstream benchmarks contain strong biases towards static representations (scene and objects), enabling high accuracy without genuine temporal reasoning.

To isolate temporal modeling, static-unbiased benchmarks were introduced: synthetic \textbf{CATER} \cite{Girdhar2020CATER:} (object permanence and snitch localization with simple geometric objects and uniform backgrounds) and real-world \textbf{Diving48} \cite{Li_2018_ECCV} (48 fine-grained diving actions with similar foregrounds and backgrounds). Using video-level sampling with 3D CNNs and their efficient depthwise variants (\textbf{V3D}) together with \textbf{Temporal Fully Connected (TFC)} blocks yields \textbf{TFCNet} \cite{zhang2022tfcnet}, which surpasses RNNs \cite{Hochreiter1997LongSM} and video transformers \cite{bertasius2021spacetime} to achieve state-of-the-art accuracy on CATER ($79.7\%$ top-1) and Diving48 V2 ($88.3\%$ top-1) with substantially fewer parameters and FLOPs.

Yet a critical question remains: \emph{do static-unbiased temporal reasoning models generalize when the visual style shifts at test time?} Controlling static bias \emph{within} a dataset prevents intra-dataset spatial shortcuts, but training and testing videos still share the same rendering style, lighting, color palette, and texture statistics. When a trained TFCNet is evaluated on stylized or domain-shifted videos, shifted spatial feature statistics propagate directly into its global temporal mixing matrices $W^{\text{connected}} \in \mathbb{R}^{C_{\text{out}} \times T \times T}$, potentially degrading long-range reasoning even when motion and object trajectories remain identical.

To test this rigorously, we apply \textbf{TeleStyle V2} \cite{telestylev2} to the testing splits of CATER and Diving48. Trained with self-distilled data triplets and Distribution Matching Distillation (DMD) \cite{dmd2}, TeleStyle V2 preserves content consistency across all four content-style regimes: \textbf{RnR} (Realistic-and-Realistic), \textbf{RnS} (Realistic-and-Stylized), \textbf{SnR} (Stylized-and-Realistic), and \textbf{SnS} (Stylized-and-Stylized). This naturally yields:
\begin{itemize}
    \item \textbf{Diving48-Style:} photorealistic diving test videos transformed into alternative realistic domains (\textbf{RnR}) and artistic domains (\textbf{RnS}).
    \item \textbf{CATER-Style:} synthetic 3D rendered test videos transformed into stylized renderings (\textbf{SnS}) and photorealistic scenes (\textbf{SnR}), forming a controlled \emph{sim-to-real} object permanence test.
\end{itemize}

To improve generalization and robustness across these shifts without losing TFCNet's efficiency, we propose \textbf{DS-TFCNet}. Our contributions are threefold:
\begin{enumerate}
    \item \textbf{TeleStyle V2 Robustness Benchmarks:} We build \textbf{CATER-Style} and \textbf{Diving48-Style} on the testing sets of CATER and Diving48 across RnR, RnS, SnR, and SnS style regimes while preserving ground-truth temporal labels.
    \item \textbf{DS-TFCNet:} We extend TFCNet with (a) a \emph{Style-Normalized TFC (SN-TFC)} operation that removes per-frame instance style statistics before channel-temporal aggregation, (b) clip-consistent MixStyle perturbation for zero-shot domain generalization (DG), and (c) dual-level spatial and temporal-relation alignment for unsupervised domain adaptation (UDA).
    \item \textbf{Unified Evaluation Protocol:} We establish a benchmark protocol comparing V3D, V3D Depthwise, SE/Non-local V3D, vanilla TFCNet, and DS-TFCNet on clean accuracy, cross-style accuracy, relative robustness drop, parameters, and GFLOPs.
\end{enumerate}
\begin{figure}[t]
  \centering
   \includegraphics[width=1\linewidth]{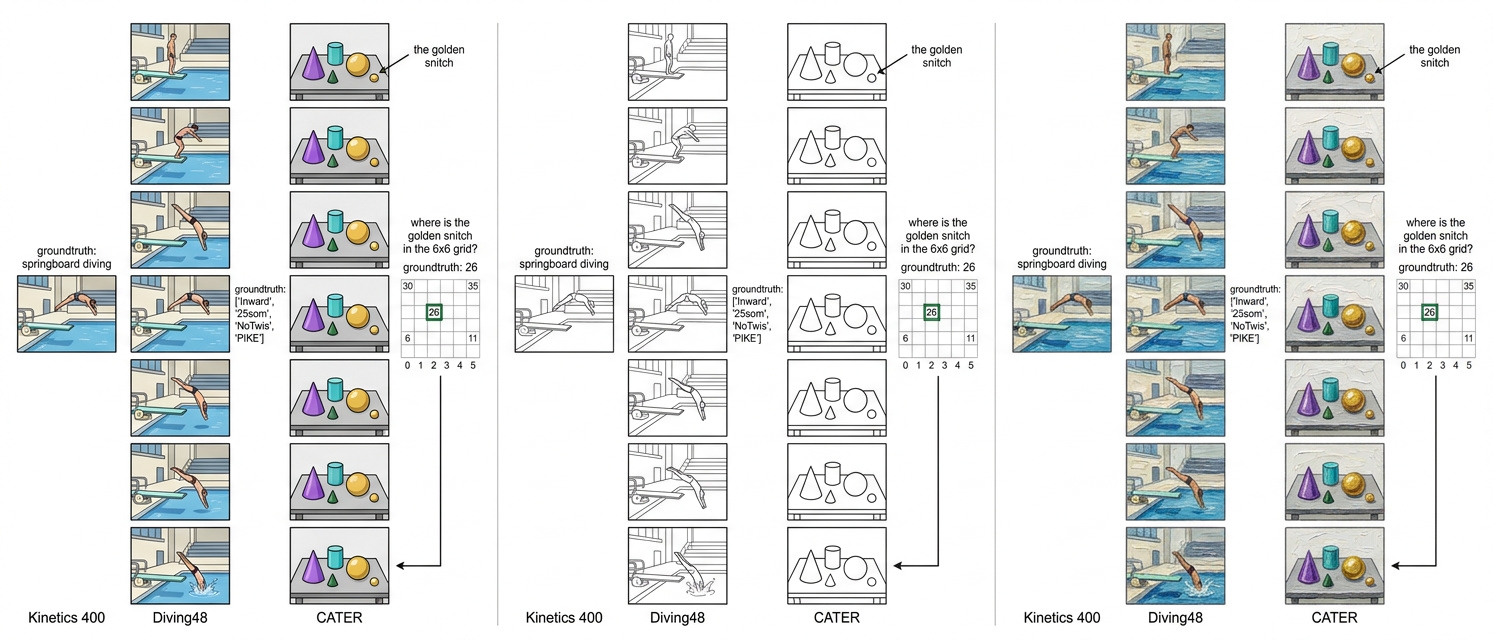}

   \caption{We demonstrate three examples of test videos from CATER-Style and Diving48-Style, where the styles are diverse and domain shifts from realism are obvious.
   }
   \label{fig:intro}
\end{figure}

\section{Related Work}

{\bf Video Classification Models.} Video architectures fall into three main families: two-stream networks combining RGB and optical flow \cite{DBLP:conf/nips/SimonyanZ14}, clip-based 3D CNNs \cite{DBLP:conf/iccv/TranBFTP15,DBLP:conf/cvpr/CarreiraZ17,nonlocal,DBLP:journals/corr/abs-1812-03982}, and long-term modeling frameworks such as CNN+RNN and vision transformers \cite{Ng15,DonahueJ2015,DBLP:conf/eccv/WangXW0LTG16,bertasius2021spacetime,zhang2020knowledge,dosovitskiy2020image,huang20204d}. Video-level 3D CNNs (V3D) and TFCNets combine TSN's uniform video-level sampling with local temporal convolutions and global TFC blocks, achieving strong accuracy-efficiency trade-offs.

{\bf Biases in Spatiotemporal Benchmarks.} Li et al.~\cite{Li_2018_ECCV} formalized static representation bias and introduced Diving48 to isolate fine-grained temporal reasoning. CATER \cite{Girdhar2020CATER:} similarly controls scene and object cues using synthetic geometric primitives for object permanence. However, intra-dataset bias control does not measure robustness to external visual style shifts, including bidirectional sim-to-real (SnR) and real-to-stylized (RnS) domain shifts.

{\bf Content-Preserving Style Transfer with Diffusion Models.} With the rapid development of diffusion models \cite{firstdiffusion,song2020score,ddpm}, image generation models have evolved from Diffusion UNets \cite{Rombach2021HighResolutionIS,Ho2022ClassifierFreeDG,podell2023sdxl} to Diffusion Transformers \cite{dit,esser2024scaling,flux2024} with flow matching \cite{flowmatching,rectifiedflow}. TeleStyle V1 \cite{telestyle,qwenstyle,styleccl} addressed content-preserving image and video stylization using photorealistic content and artistic style pairs. TeleStyle V2 \cite{telestylev2} extends this via self-distillation triplets supporting RnR, RnS, SnR, and SnS transfers, DMD \cite{dmd2} to fix content consistency degradation caused by supervised fine-tuning, and a prompt enhancer powered by Qwen2.5-VL-7B \cite{bai2025qwen2} to resolve content/style reference order confusion. These properties make TeleStyle V2 well suited for transforming video test sets without corrupting fine-grained motion or object positions. H3 Restyle \cite{h3restyle} further trains content-preserving style transfer based on the 33B video generation model FL2VA \cite{h3}, surpassing its 33B Image generation counterpart \cite{h3image}. PromptRoute\cite{promptroute} unifies subject customization \cite{gemini3pro,gpt4o,zhang2023forgedit,labs2025flux,fastimagic,gpt5,flux-2-2025,zhang2024hyper} and style transfer \cite{wang2023styleadapter,gatys2016image,gatys2016preserving,zhang2025cdst}
in one 20B model. 
{\bf Domain Adaptation and Generalization.} Unsupervised domain adaptation (UDA) aligns labeled source and unlabeled target domains via adversarial learning with a Gradient Reversal Layer (GRL) or distribution discrepancy losses such as Maximum Mean Discrepancy (MMD). Domain generalization (DG) removes target-domain access during training through instance normalization and feature-level style perturbation (MixStyle). DS-TFCNet integrates these mechanisms directly into TFCNet's channel-averaged temporal operator.

\section{Preliminaries: V3D and TFCNet}
\label{sec:prelim}

{\bf Video-level Sampling and V3D.} Video-level sampling uniformly divides an input video of arbitrary length into $T$ segments, selecting one random frame per segment during training and the center frame during inference, producing $V_{\text{input}} \in \mathbb{R}^{B \times C \times T \times H \times W}$. We adopt V3D ResNet50 (SlowPath \cite{DBLP:journals/corr/abs-1812-03982}) and the efficient V3D Depthwise variants (ResNet18/50), which insert Residual Depthwise (RDW) \cite{DBLP:conf/cvpr/HeZRS16} temporal convolutions:
\begin{equation}
O_j = V_c + W^{\text{depthwise}}_{jc} * V_c, \quad c = j,
\label{eq:rdw}
\end{equation}
summarized in \cref{tab:arch}.

\newcommand{\blocktbasic}[2]{\multirow{4}{*}{\(\left[\begin{array}{c} \text{1\x3\x3, #1}\\[-.1em] \text{RDW 3\x1\x1, #1}\\[- .1em]\text{1\x3\x3, #1}\\\text{RDW 3\x1\x1, #1}\end{array}\right]\)\x#2}}
\newcommand{\blockb}[3]{\multirow{3}{*}{\(\left[\begin{array}{c}\text{1\x1\x1, #2}\\[-.1em] \text{1\x3\x3, #2}\\[-.1em] \text{1\x1\x1, #1}\end{array}\right]\)\x#3}}
\newcommand{\blockt}[3]{\multirow{3}{*}{\(\left[\begin{array}{c}\text{3\x1\x1, #2}\\[-.1em] \text{1\x3\x3, #2}\\[-.1em] \text{1\x1\x1, #1}\end{array}\right]\)\x#3}}
\newcommand{\blockdwt}[3]{\multirow{4}{*}{\(\left[\begin{array}{c}\text{1\x1\x1, #2}\\[-.1em] \text{RDW 3\x1\x1, #2}\\\text{1\x3\x3, #2}\\[-.1em] \text{1\x1\x1, #1}\end{array}\right]\)\x#3}}
\begin{table}[t]
\footnotesize
\centering
\adjustbox{max width=\textwidth}{
\begin{tabular}{c|c|c|c}
{layer} & TSN ResNet50 & V3D ResNet50 & output size \\
\shline
conv$_1$ & 1\x7\x7, 64, stride 1, 2, 2 & 1\x7\x7, 64, stride 1, 2, 2 & 32\x112\x112 \\
\hline
\multirow{3}{*}{res$_2$} & \blockb{256}{64}{3} & \blockb{256}{64}{3} & \multirow{3}{*}{32\x56\x56} \\
 & & & \\
 & & & \\
\hline
\multirow{3}{*}{res$_3$} & \blockb{512}{128}{4} & \blockb{512}{128}{4} & \multirow{3}{*}{32\x28\x28} \\
 & & & \\
 & & & \\
\hline
\multirow{3}{*}{res$_4$} & \blockb{1024}{256}{6} & \blockt{1024}{256}{6} & \multirow{3}{*}{32\x14\x14} \\
 & & & \\
 & & & \\
\hline
\multirow{3}{*}{res$_5$} & \blockb{2048}{512}{3} & \blockt{2048}{512}{3} & \multirow{3}{*}{32\x7\x7} \\
 & & & \\
 & & & \\
\hline
\multicolumn{3}{c|}{3D global average pool, fc} & 1\x1\x1 \\
\hline
\hline
{layer} & V3D Depthwise ResNet18 & V3D Depthwise ResNet50 & output size \\
\shline
conv$_1$ & 1\x7\x7, 64, stride 1, 2, 2 & 1\x7\x7, 64, stride 1, 2, 2 & 32\x112\x112 \\
\hline
\multirow{4}{*}{res$_2$} & \blocktbasic{64}{2} & \blockb{256}{64}{3} & \multirow{4}{*}{32\x56\x56} \\
 & & & \\
 & & & \\
 & & & \\
\hline
\multirow{4}{*}{res$_3$} & \blocktbasic{128}{2} & \blockdwt{512}{128}{4} & \multirow{4}{*}{32\x28\x28} \\
 & & & \\
 & & & \\
 & & & \\
\hline
\multirow{4}{*}{res$_4$} & \blocktbasic{256}{2} & \blockdwt{1024}{256}{6} & \multirow{4}{*}{32\x14\x14} \\
 & & & \\
 & & & \\
 & & & \\
\hline
\multirow{4}{*}{res$_5$} & \blocktbasic{512}{2} & \blockdwt{2048}{512}{3} & \multirow{4}{*}{32\x7\x7} \\
 & & & \\
 & & & \\
 & & & \\
\hline
\multicolumn{3}{c|}{3D global average pool, fc} & 1\x1\x1 \\
\end{tabular}
}
\caption{Base V3D and V3D Depthwise architectures for input size $32 \times 224 \times 224$. RDW denotes the Residual Depthwise temporal block in \cref{eq:rdw}.}
\label{tab:arch}
\end{table}

{\bf Simplified TFC Operation.} Given permuted features $V \in \mathbb{R}^{BHW \times C_{\text{in}} \times T}$, sharing the temporal fully connected kernel $W^{\text{connected}}_j \in \mathbb{R}^{T \times T}$ across input channels and exchanging summation order with channel-mean normalization gives:
\begin{equation}
O = \cup_j^{C_{\text{out}}} W^{\text{connected}}_j \left( \frac{1}{C_{\text{in}}} \sum_{c=1}^{C_{\text{in}}} V_c \right),
\label{eq:tfc}
\end{equation}
reducing parameters to $C_{\text{out}} T^2$ and FLOPs to $B C_{\text{out}} H W T^2$, which is $\frac{C_{\text{in}} K}{T}\times$ cheaper than standard 1D temporal convolution when $C_{\text{in}} \gg T$. TFC branches are placed in parallel with the first convolution of every other residual block in \texttt{res$_3$} and \texttt{res$_4$} (V3D / V3D Depthwise) or every block in \texttt{res$_4$} and \texttt{res$_5$} (TSN).

\section{Stylized Robustness Benchmarks via TeleStyle V2}
\label{sec:benchmark}

Given a clean testing set $\mathcal{D}_{\text{test}} = \{(x_i, y_i)\}_{i=1}^{N}$, we construct $M$ stylized target test domains $\{\mathcal{D}_{\text{test}}^{(s)}\}_{s=1}^{M}$ using TeleStyle V2:
\begin{equation}
\mathcal{D}_{\text{test}}^{(s)} = \{(\mathcal{G}_{\text{style}}(x_i; r_s, p_s),\, y_i)\}_{i=1}^{N},
\end{equation}
where $\mathcal{G}_{\text{style}}$ is TeleStyle V2 conditioned on style reference $r_s$ and Qwen2.5-VL-7B enhanced prompt $p_s$. Because DMD preserves fine spatial structure, object trajectories in CATER and diver pose dynamics in Diving48 remain intact, keeping ground-truth labels $y_i$ valid.

{\bf Stylization Modes.} We evaluate two video generation modes: (1) \emph{Temporally Coherent Mode} (primary), stylizing an anchor frame with TeleStyle V2 and propagating style across the clip to isolate pure domain shift; and (2) \emph{Per-Frame Independent Mode}, applying TeleStyle V2 independently per sampled frame with fixed $(r_s, p_s)$ to stress-test robustness against temporal appearance flicker.

{\bf Benchmark Suites.}
\begin{itemize}
    \item \textbf{CATER-Style (1,650 val videos $\times M$ styles):} Covers \emph{SnR (Sim-to-Real)} photorealistic references (e.g., wood tabletop, studio concrete, sunlit room, asphalt) and \emph{SnS (Stylized-to-Stylized)} artistic styles (e.g., anime cel-shading, charcoal sketch, watercolor, oil painting).
    \item \textbf{Diving48-Style (2,000 test videos $\times M$ styles):} Covers \emph{RnR (Realistic Shift)} references (e.g., night/dusk lighting, overcast haze, vintage film, HDR contrast) and \emph{RnS (Artistic Stylization)} references (e.g., oil painting, ink wash, comic/anime, pencil sketch).
\end{itemize}

{\bf Robustness Metrics.} Writing $\mathrm{Acc}_{\text{clean}}$ for clean top-1 accuracy and $\mathrm{Acc}_s$ for style domain $s \in \{1,\dots,M\}$, we report:
\begin{equation}
\mathrm{mAcc}_{\text{style}} = \frac{1}{M}\sum_{s=1}^{M} \mathrm{Acc}_s, \qquad
\mathrm{Drop}_{\text{abs}} = \mathrm{Acc}_{\text{clean}} - \mathrm{mAcc}_{\text{style}}, \qquad
\mathrm{RR} = \frac{\mathrm{mAcc}_{\text{style}}}{\mathrm{Acc}_{\text{clean}}} \times 100\%,
\end{equation}
along with mean snitch grid distance $\mathrm{mL1}_{\text{style}}$ on CATER-Style.

\section{DS-TFCNet: Domain-Adaptive Temporal Fully Connected Networks}
\label{sec:method}

Because \cref{eq:tfc} averages raw channel activations before applying $W^{\text{connected}} \in \mathbb{R}^{C_{\text{out}} \times T \times T}$, domain shifts that alter first- and second-order channel statistics ($\mu_{b,c,t}, \sigma_{b,c,t}$) directly bias the global temporal signal. \textbf{DS-TFCNet} mitigates this with three lightweight components while keeping V3D's local temporal convolutions intact.

{\bf 1. Style-Normalized TFC (SN-TFC).} Before channel averaging inside each TFC branch, we apply per-frame spatial Instance Normalization to strip frame-level style statistics while keeping spatial layouts:
\begin{equation}
\widehat{V}_{b,c,t,h,w} = \gamma_c \cdot \frac{V_{b,c,t,h,w} - \mu_{b,c,t}}{\sqrt{\sigma_{b,c,t}^2 + \epsilon}} + \beta_c,
\label{eq:sn}
\end{equation}
where $\mu_{b,c,t}$ and $\sigma_{b,c,t}^2$ are computed over $(H,W)$ for each $(b,c,t)$, and $(\gamma_c, \beta_c)$ are learnable affine parameters. The SN-TFC output is then:
\begin{equation}
O = \cup_j^{C_{\text{out}}} W^{\text{connected}}_j \left( \frac{1}{C_{\text{in}}} \sum_{c=1}^{C_{\text{in}}} \widehat{V}_c \right).
\label{eq:sn-tfc}
\end{equation}
This adds only $2C_{\text{in}}$ parameters per SN-TFC block (\cref{alg:sn_tfc}).

{\bf 2. Clip-Consistent MixStyle (DG).} During training, we apply stochastic MixStyle after \texttt{res$_2$} and \texttt{res$_3$} with probability $p_{\text{mix}}$, sharing $\lambda \sim \mathrm{Beta}(\alpha, \alpha)$ and batch permutation $\tilde{b}$ across all $T$ frames to preserve intra-video temporal coherence:
\begin{equation}
\mathrm{MixStyle}(V_b) = (\lambda \sigma_b + (1-\lambda)\sigma_{\tilde{b}}) \odot \frac{V_b - \mu_b}{\sqrt{\sigma_b^2 + \epsilon}} + (\lambda \mu_b + (1-\lambda)\mu_{\tilde{b}}),
\end{equation}
where $\mu_b, \sigma_b \in \mathbb{R}^{C \times 1 \times 1 \times 1}$ are computed across $(T,H,W)$.

{\bf 3. Dual-Level Alignment and Consistency (UDA).} When unlabeled target videos $\mathcal{D}_{\mathcal{T}}$ are available, we combine spatial adversarial alignment ($\mathcal{L}_{\text{dom}}^{\text{sp}}$ via a GRL domain discriminator $D_{\text{sp}}$ on frame-level pooled features $z^{\text{sp}}_{b,t}$), temporal-relation alignment ($\mathcal{L}_{\text{dom}}^{\text{temp}}$ minimizing squared MMD between source and target normalized $T \times T$ temporal Gram matrices $G^{(\ell)}$ of each SN-TFC output), and consistency/pseudo-labeling ($\mathcal{L}_{\text{cons}}$ with KL consistency across style views plus confidence-thresholded pseudo-label cross-entropy):
\begin{equation}
\mathcal{L}_{\text{total}} = \mathcal{L}_{\text{cls}} + \lambda_{\text{sp}} \mathcal{L}_{\text{dom}}^{\text{sp}} + \lambda_{\text{temp}} \mathcal{L}_{\text{dom}}^{\text{temp}} + \lambda_{\text{cons}} \mathcal{L}_{\text{cons}}.
\end{equation}
In the \textbf{DG} setting (no target data), $\lambda_{\text{sp}} = \lambda_{\text{temp}} = 0$. In the optional \textbf{TTA} setting, only $(\gamma_c, \beta_c)$ and BatchNorm statistics are adapted online by entropy minimization.

\begin{algorithm}[t]
\caption{Pseudocode of Style-Normalized TFC (SN-TFC) Operation in PyTorch-like style.}
\label{alg:sn_tfc}
\definecolor{codeblue}{rgb}{0.25,0.5,0.5}
\lstset{
  backgroundcolor=\color{white},
  basicstyle=\fontsize{7.2pt}{7.2pt}\ttfamily\selectfont,
  columns=fullflexible,
  breaklines=true,
  captionpos=b,
  commentstyle=\fontsize{7.2pt}{7.2pt}\color{codeblue},
  keywordstyle=\fontsize{7.2pt}{7.2pt},
}
\begin{lstlisting}[language=python]
import torch
import torch.nn as nn

class SN_TFC(nn.Module):
    def __init__(self, in_channels=1024, out_channels=1024, time=32, eps=1e-5):
        super(SN_TFC, self).__init__()
        self.norm = nn.InstanceNorm2d(in_channels, eps=eps, affine=True)
        self.fc = nn.Linear(time, time * out_channels, bias=False)
        self.c_out = out_channels

    def forward(self, input):
        b, c_in, t, h, w = input.shape
        x = input.permute(0, 2, 1, 3, 4).contiguous().view(b * t, c_in, h, w)
        x = self.norm(x)
        x = x.view(b, t, c_in, h, w).permute(0, 3, 4, 2, 1).contiguous()
        x = x.view(b * h * w, c_in, t)
        x = torch.mean(x, dim=1)
        x = self.fc(x)
        x = x.view(b, h, w, self.c_out, t).permute(0, 3, 4, 1, 2).contiguous()
        return x
\end{lstlisting}
\end{algorithm}

\section{Experiments}
\label{sec:exp}

\subsection{Datasets and Implementation Details}
We use \textbf{CATER} \cite{Girdhar2020CATER:} (3,850 training / 1,650 validation videos, 36 grid classes, 300 frames) and \textbf{Diving48 V2} \cite{Li_2018_ECCV} (16k training / 2k test videos, 48 classes, avg 158 frames). For both datasets, original training splits serve as the clean source domain, while TeleStyle V2 transforms the testing/validation splits into \textbf{CATER-Style} (SnR, SnS) and \textbf{Diving48-Style} (RnR, RnS).

All models are initialized from ImageNet-1k \cite{DBLP:conf/cvpr/DengDSLL009} weights. Frames are resized to $320 \times 240$, randomly cropped to $224 \times 224$ during training, and center-cropped to $224 \times 224$ during testing with $T=32$ uniformly sampled segments (plus $3$-crop evaluation on Diving48 V2). We train using SGD (initial LR $0.01$, weight decay $10^{-5}$, momentum $0.9$, total batch size $64$ across 8 GPUs) for 90 epochs, dropping LR by $10\times$ at epochs 35 and 65. MixStyle uses $\alpha=0.1, p_{\text{mix}}=0.5$.

\subsection{Clean Source-Domain Baselines}
\cref{tab:cater_clean} and \cref{tab:diving_clean} preserve the clean source-domain results of TFCNet and prior baselines on CATER and Diving48 V2. On Diving48 V1, for completeness, TFCNet ResNet50 achieves $56.3\%$ top-1 compared to CorrNet ResNet101's $44.7\%$ \cite{wang2020video}.

\begin{table}[t]
\centering
\adjustbox{max width=\textwidth}{
\begin{tabular}{c|c|c|c|c|c|c|c}
\hline
{Model} & {Backbone} & {Input / Sampling} & {Top-1} & {Top-5} & {L1 Loss} & {Params} & {GFLOPs} \\
\hline
Tracking \cite{zhu2018distractoraware} & SiamRPN & all frames & 33.9 & -- & 2.40 & -- & -- \\
R3D \cite{nonlocal} & ResNet50 & $64 \times 10 \times 3$ (clip) & 57.4 & 78.4 & 1.40 & -- & -- \\
R3D+LSTM \cite{Girdhar2020CATER:} & ResNet50 & $64 \times 10 \times 1$ (clip) & 60.2 & 81.8 & 1.20 & -- & -- \\
R3D+NL \cite{nonlocal} & ResNet50 & $32 \times 10 \times 3$ (clip) & 26.7 & 68.9 & 2.60 & -- & -- \\
R3D+NL+LSTM \cite{Girdhar2020CATER:} & ResNet50 & $32 \times 10 \times 1$ (clip) & 46.2 & 69.9 & 1.50 & -- & -- \\
V4D \cite{zhangv4d} & ResNet50 & $8 \times 10 \times 3$ (hybrid) & 47.2 & 72.1 & -- & 36.42M & 934.0 \\
\hline
TSN \cite{wang2016temporal}& ResNet50 & $1 \times 32 \times 1$ (video) & 34.1 & 57.0 & 2.33 & 23.58M & 131.5 \\
TFC TSN \cite{zhang2022tfcnet} & ResNet50 & $1 \times 32 \times 1$ (video) & 73.6 & 92.3 & 0.68 & 26.65M & 132.1 \\
V3D \cite{zhang2022tfcnet}& ResNet50 & $1 \times 32 \times 1$ (video) & 77.9 & 94.0 & 0.54 & 31.63M & 167.7 \\
SE V3D \cite{zhang2022tfcnet}& ResNet50 & $1 \times 32 \times 1$ (video) & 77.0 & -- & -- & 34.14M & 167.9 \\
Non-local V3D \cite{nonlocal} & ResNet50 & $1 \times 32 \times 1$ (video) & 78.6 & -- & -- & 34.62M & 195.4 \\
TFC V3D \cite{zhang2022tfcnet}& ResNet50  & $1 \times 32 \times 1$ (video) & 79.5 & 94.0 & 0.50 & 32.68M & 168.0 \\
V3D Depthwise \cite{zhang2022tfcnet} & ResNet18 & $1 \times 32 \times 1$ (video) & 76.1 & 93.5 & 0.57 & 11.19M & 58.3 \\
TFC V3D Depthwise\cite{zhang2022tfcnet} & ResNet18 & $1 \times 32 \times 1$ (video) & 77.4 & 94.3 & 0.52 & 11.97M & 58.6 \\
V3D Depthwise \cite{zhang2022tfcnet}& ResNet50 & $1 \times 32 \times 1$ (video) & 76.6 & 94.6 & 0.51 & 23.59M & 131.6 \\
TFC V3D Depthwise\cite{zhang2022tfcnet} & ResNet50 & $1 \times 32 \times 1$ (video) & {79.7} & {95.5} &  {0.47} & 24.64M & 132.0 \\
\hline
DS-TFCNet (DG, ours) & ResNet50 DW & $1 \times 32 \times 1$ (video) &  80.7 & \bd{97.0} & 0.41 & 24.65M & 132.0 \\
DS-TFCNet (UDA, ours) & ResNet50 DW & $1 \times 32 \times 1$ (video) & \bd{81.4} & 95.7 & \bd{0.39} & 24.65M & 132.0 \\
\hline
\end{tabular}
}
\caption{Clean source-domain results on \textbf{CATER} snitch localization. }
\label{tab:cater_clean}
\end{table}

\begin{table}[t]
\centering
\adjustbox{max width=\textwidth}{
\begin{tabular}{c|c|c|c|c|c|c}
\hline
{Model} & {Backbone} & {segment $\times$ crop} & {Top-1} & {Top-5} & {Params} & {GFLOPs} \\
\hline
SlowFast \cite{DBLP:journals/corr/abs-1812-03982} & ResNet101 & $128 \times 3$ & 77.6 & -- & 53.7M & 213\x3 \\
TimeSformer-L \cite{bertasius2021spacetime} & TimeSformer & $96 \times 3$ & 81.0 & -- & 121.4M & 2380\x3 \\
\hline
TFC V3D Depthwise & ResNet50 & $32 \times 1$ & 87.9 & 98.2 & 24.65M & 132.1 \\
TFC V3D Depthwise & ResNet50 & $32 \times 3$ & {88.3} & \bd{98.3} & 24.65M & 132.1\x3 \\
\hline
DS-TFCNet (DG, ours) & ResNet50 DW & $32 \times 3$ & 86.8 & 97.9 & 24.66M & 132.1 \\
DS-TFCNet (UDA, ours) & ResNet50 DW & $32 \times 3$ & \textbf{88.7} & 98.1 & 24.66M & 132.1\x3 \\
\hline
\end{tabular}
}
\caption{Clean source-domain results on \textbf{Diving48 V2}.}
\label{tab:diving_clean}
\end{table}

\subsection{Robustness Evaluation on CATER-Style and Diving48-Style}
 We conduct the TeleStyle V2 cross-style robustness evaluation comparing vanilla baselines against DS-TFCNet under both SnR/SnS (CATER-Style) and RnR/RnS (Diving48-Style) shifts. Our DS-TFCNets achieves new state-of-the-art performance.
\begin{table}[t]
\centering
\adjustbox{max width=\textwidth}{
\begin{tabular}{c|c|cccc|cccc}
\hline
\multirow{2}{*}{Model} & \multirow{2}{*}{Setting} & \multicolumn{4}{c|}{\textbf{CATER-Style} (Top-1 \%)} & \multicolumn{4}{c}{\textbf{Diving48-Style} (Top-1 \%)} \\
 & & Clean & SnR & SnS & RnR & Clean & RnS & SnS & RnR \\
\hline
TFC V3D DW ResNet50 & Zero-shot & 79.7 & 31.7 & 30.1 & 77.4 & 88.3 & 44.4 & 41.8 & 80.5 \\
\hline
DS-TFCNet (ours) & DG & 80.7& 77.2 & 77.5 & 79.6 & 86.8 & 81.9 & 80.7 & 86.1 \\
DS-TFCNet (ours) & UDA & 81.4 & 80.2 & 79.4 & 81.1 & 88.7 & 85.0 & 84.4 & 87.4 \\
\hline
\end{tabular}
}
\caption{Robustness evaluation  on \textbf{CATER-Style} (SnR: sim-to-real, SnS: stylized-to-stylized) and \textbf{Diving48-Style} (RnR: realistic shift, RnS: artistic stylization) generated with TeleStyle V2.}
\label{tab:robustness}
\end{table}

\section{Conclusion}
We extend static-unbiased temporal reasoning evaluation beyond single-domain testing by constructing \textbf{CATER-Style} and \textbf{Diving48-Style} with \textbf{TeleStyle V2}, spanning SnR, SnS, RnR, and RnS content-preserving shifts while preserving temporal ground-truth labels. To achieve style-invariant long-range temporal reasoning without sacrificing TFCNet's efficiency, we propose \textbf{DS-TFCNet}, combining Style-Normalized TFC (SN-TFC), clip-consistent MixStyle, and dual-level spatial and temporal-relation alignment.

\bibliography{iclr2024_conference}
\bibliographystyle{iclr2024_conference}

\end{document}